\documentclass[11pt]{article}
\usepackage[preprint]{acl}
\usepackage{times}
\usepackage{latexsym}
\usepackage[T1]{fontenc}
\usepackage{microtype}
\usepackage{graphicx}
\usepackage{xcolor}
\usepackage{etoolbox}
\patchcmd{\section}{\bfseries}{\color{black}\bfseries}{}{\PackageError{liger}{Section color patch failed}{}}
\patchcmd{\subsection}{\bfseries}{\color{black}\bfseries}{}{\PackageError{liger}{Subsection color patch failed}{}}
\patchcmd{\subsubsection}{\bfseries}{\color{black}\bfseries}{}{\PackageError{liger}{Subsubsection color patch failed}{}}

\usepackage{amsmath,amssymb,booktabs,array,multirow}
\usepackage{caption}
\usepackage{flafter,placeins,needspace}
\title{\texorpdfstring{\textcolor{black}{Accelerating Learned Sparse Attention \\via Low-bit Indexing with Grouped Execution and Refinement}}{Accelerating Learned Sparse Attention via Low-bit Indexing with Grouped Execution and Refinement}}
\author{
Jiayang Shi,
Zhichao Sun,
Tao Ji\thanks{Corresponding authors.},
\bfseries Tao Gui\footnotemark[2],
Qi Zhang\footnotemark[2],
Xuanjing Huang\\
Fudan University \\
\small{
 \href{mailto:jyshi26@m.fudan.edu.cn}{jyshi26@m.fudan.edu.cn} \quad\quad
    \href{mailto:taoji@fudan.edu.cn, tgui@fudan.edu.cn, qz@fudan.edu.cn}{\{taoji,~tgui,~qz\}@fudan.edu.cn} 
   }
}
\begin{document}
\hypersetup{hidelinks}
\setcounter{footnote}{1}
\maketitle
\begin{figure}[!t]
  \centering
  {\color{black}\bfseries\makebox[\linewidth][l]{(a) DSA data flow}}
  \includegraphics[width=\linewidth,trim=450bp 63bp 877bp 62bp,clip]{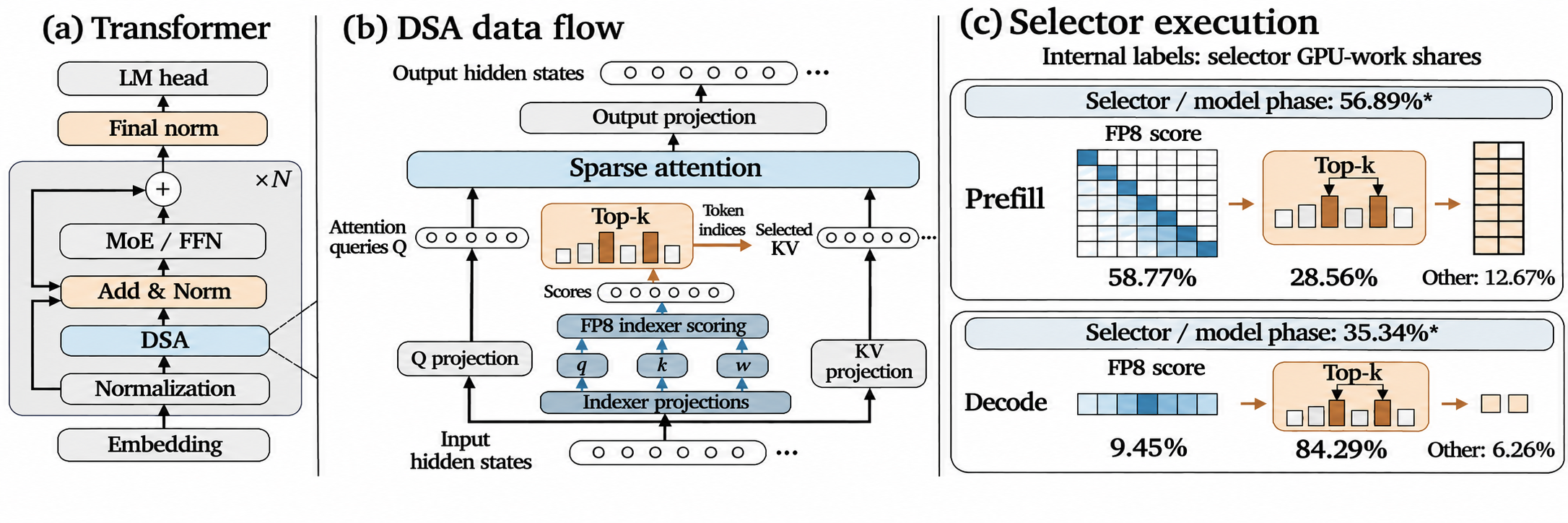}
  {\color{black}\bfseries\makebox[\linewidth][l]{(b) Selector execution}}
  \includegraphics[width=\linewidth,trim=1310bp 63bp 0bp 58bp,clip]{figures/dsa-execution-v9-muted.png}
  \caption{\textcolor{black}{DSA and its native selector in DeepSeek-V3.2 at 128K context.
  }}
  \label{fig:dsa-execution}
  \vspace{-7mm}
\end{figure}

\begin{abstract}
{\color{black}
Sparse attention limits attention computation to selected tokens, but
its indexer can still require an expensive search over the full prefix.
We present \textsc{LIGER}, an indexer that targets the distinct
bottlenecks of prefill and decode. During prefill, low-bit scoring with
query and head grouping makes expanded candidate pools affordable;
per-query refinement then uses native indexer scores. During decode,
low-bit score bins accelerate selection while retaining native FP8
scoring. Operand reuse, shared candidate storage, and kernel fusion
reduce memory traffic. On DeepSeek-V3.2 at 128K context, \textsc{LIGER}
achieves $6.74\times$ prefill-selector speedup with $98.34\%$ retrieval
recall and up to $1.67\times$ end-to-end speedup. Evaluations on
DeepSeek-V3.2 and GLM-5.2 show broadly preserved downstream quality,
with most metrics dropping by under one percentage point.%
\footnote{{\color{black}Our code is available at~\url{https://github.com/sjyouuuuug/Liger-DSA}.\par}}
\par}
\end{abstract}

\section{Introduction}
\label{sec:introduction}
\begingroup
\color{black}
\emergencystretch=1em

{\color{black}Long-context LLMs repeatedly retrieve information from growing token histories
(now reaching up to millions of tokens, \citealp{liu2025thusspake}).
Efficient attention has become a major research direction for LLMs.
FlashAttention uses I/O-aware tiling to reduce GPU memory traffic for exact
attention~\cite{dao2022flashattention}.
{\color{black}FlashAttention-2 improves work partitioning, while
FlashAttention-3 exploits asynchronous execution and low-precision
arithmetic~\cite{dao2024flashattention2,shah2024flashattention3}.}
Flash Linear Attention uses chunkwise
parallelism to run linear attention efficiently on GPUs~\cite{yang2024gla}, and
sparse attention methods such as DeepSeek Sparse Attention (DSA) restrict each query
to a subset of historical tokens~\cite{deepseek2025v32}.
{\color{black}Several LLMs use DSA or its variants, including the
GLM-5 series~\citeyearpar{glm5team2026glm5},
Hy4 series~\citeyearpar{liu2026dfly2},
Kimi K3.1~\citeyearpar{moonshot2026kimik31pro}, and
Mistral Large 4~\citeyearpar{mistral2026large4}.}\par}

In DSA, a dedicated indexer scores each causally visible key using a weighted
sum of inner products across query heads and passes the top-$k$ token indices
to the sparse attention operator. For a prefill of $L$ tokens, this reduces
attention to $O(Lk)$ work and leaves a full-prefix search (i.e., $O(L^2)$
scoring work). Our profiling of DeepSeek-V3.2 (Figure~\ref{fig:dsa-execution}) shows
that top-$k$ selection accounts for 28.56\% and 84.29\% of the selector's GPU
work during prefill and decoding, respectively.
Prior studies have also identified the DSA indexer as a
bottleneck~\cite{bai2026indexcache,xu2026hisa}. With the per-query token-index
interface fixed, the central challenge is to \emph{accelerate the selector
while maintaining high retrieval recall}.

{\clubpenalty=10000
IndexCache~\citeyearpar{bai2026indexcache} and
IndexShare~\citeyearpar{zai2026glm52} reuse token selections across layers,
while HISA~\citeyearpar{xu2026hisa}, MISA~\citeyearpar{zhou2026misa}, and
PIVOT~\citeyearpar{liu2026pivot} reduce search work through block filtering,
head routing, and shared scans, respectively. These methods support both
prefill and decoding and can change the native top-$k$ set.
DoSA~\citeyearpar{meng2026dosa} preserves exact top-$k$ in both phases
through certified pruning. Phase-specific methods include
AttentionIndex~\citeyearpar{park2026attentionindex} for approximate prefill
search and GVR~\citeyearpar{cheng2026gvr} for exact decoding selection.\par}

{\color{black}RaBitQ~\citeyearpar{gao2024rabitq} and Extended
RaBitQ~\citeyearpar{gao2025multibitrabitq} motivate our use of compact key
codes for approximate scoring. TurboQuant~\citeyearpar{zandieh2026turboquant}
uses low-bit quantization to compress the KV cache, and
SageAttention2~\citeyearpar{zhang2025sageattention2} accelerates attention
with INT4 matrix multiplication. We present \textsc{LIGER}
(Low-bit Indexing with Grouped Execution and Refinement).
In prefill, packed keys reduce memory traffic, and low-bit scoring with
query and head grouping makes larger shared candidate pools affordable.
Each query then reranks its candidates using native indexer scores.
In decoding, \textsc{LIGER} fuses histogram construction with native FP8
scoring and uses the resulting score bins for top-$k$ selection.\par}

{\color{black}Our contributions are:\par
\textbullet\ We combine low-bit scoring, query grouping, and learned head
grouping to build larger shared candidate pools for per-query refinement.\par
\textbullet\ We build a score histogram during native FP8 scoring and use it
to locate the top-$k$ cutoff bin.\par
\textbullet\ On DeepSeek-V3.2 at 128K, \textsc{LIGER} delivers up to
$1.67\times$ end-to-end and $1.71\times$ TTFT speedups. At an extrapolated
context length of 256K, it delivers a $10.46\times$ prefill selector
speedup with $95.64\%$ recall.\par}

\par\endgroup

\begingroup
\color{black}
\emergencystretch=1em
\section{Background and Problem Definition}
\label{sec:background}

{\color{black}\paragraph{DSA.}
Prefill processes prompt queries in parallel, whereas decode processes one new query per
request against its growing history. DSA uses a learned indexer to select token positions
before the attention operator retrieves their key-value entries~\cite{deepseek2025v32}.
For one layer, let $\mathcal{V}_t$ denote the token positions visible to query $t$ after
causal masking. With $H$ indexer heads of dimension $d$, the score for token $s$ is
\begin{equation}
 I_{t,s}=\sum_{h=1}^{H}w_{t,h}
 \operatorname{ReLU}(\mathbf{q}_{t,h}^{\mathsf T}\textcolor{black}{\mathbf{k}}_s),
 \quad s\in\mathcal{V}_t,
 \label{eq:dsa-score}
\end{equation}
where $\mathbf{q}_{t,h}$ and $w_{t,h}$ are the query vector and weight of head $h$, and
$\textcolor{black}{\mathbf{k}}_s$ is the indexer key shared across heads. These representations are distinct
from the key-value entries used by attention. Given projected inputs,
scoring $Q$ queries against at most $L$ keys costs $O(QLHd)$ before Top-K selection:
$O(L^2Hd)$ for full prefill and $O(LHd)$ per decode step and request.

\paragraph{Retrieval recall.}
As in approximate nearest-neighbor search, we measure retrieval quality by the overlap
between the returned identifiers and a reference Top-K set
{\color{black}\cite{aguerrebere2023lvq,johnson2021faiss}}.
Here, the reference is defined by the DSA score rather than Euclidean distance or cosine
similarity. {\color{black}Let $k_t=\min(k,|\mathcal{V}_t|)$ and let
$\mathcal{S}^{\mathrm{nat}}_t$ be the set of $k_t$ token positions returned by the native
indexer. An alternative selector must return a set $\widehat{\mathcal{S}}_t
\subseteq\mathcal{V}_t$ of size $k_t$.} We define
\begin{equation}
 \operatorname{Recall@}k(t)=
 \frac{|\widehat{\mathcal{S}}_t\cap\mathcal{S}^{\mathrm{nat}}_t|}{k_t}.
 \label{eq:recall}
\end{equation}
A recall of one means that all reference identifiers are recovered, irrespective of their
order. The reference uses the native implementation's numerical precision.\par}

{\color{black}\paragraph{Optimization objective.}
Given the same indexer inputs and token budget, the goal is to reduce selector latency
while maintaining high Recall@$k$ relative to the native indexer. Latency includes all
work needed to return the selected token indices and is compared under matched execution
settings. At the request level, we measure time to first token (TTFT), time per output
token after the first (TPOT), and end-to-end latency through the final token. We evaluate
downstream task quality separately.\par}

\par\endgroup

\begingroup
\color{black}
\emergencystretch=1em
\section{LIGER Design}
\label{sec:design}

\begin{figure*}[t]
 \centering
 \includegraphics[width=\textwidth]{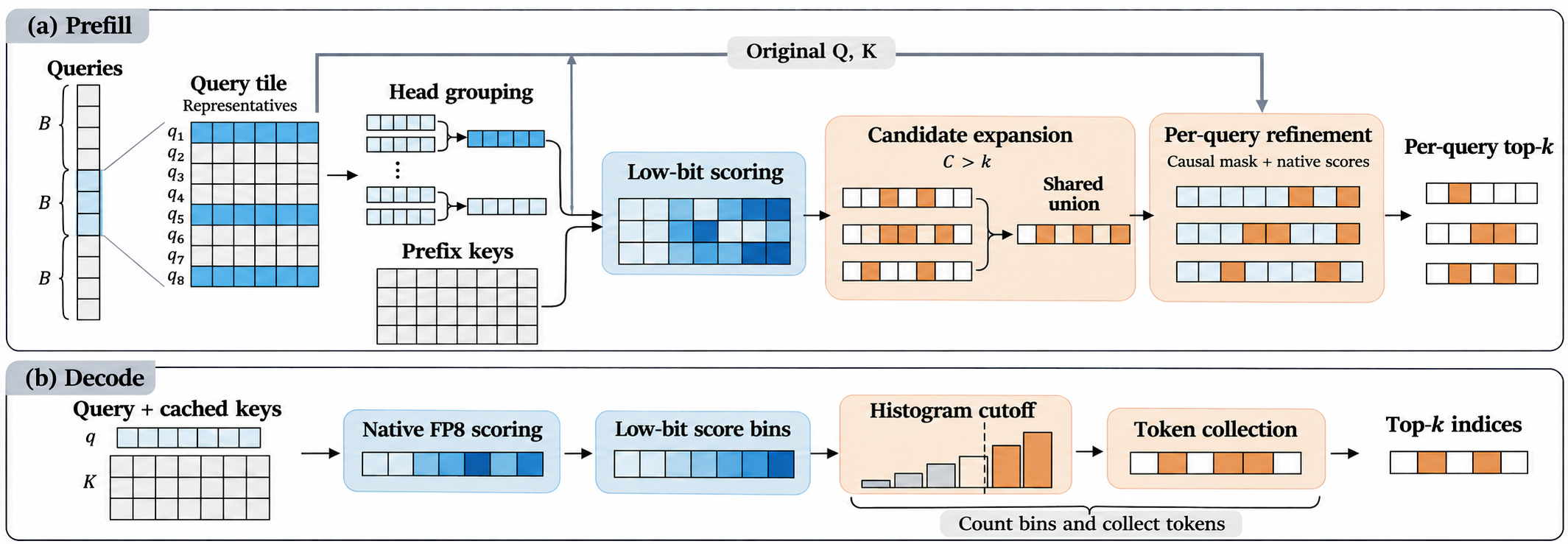}
 \caption{\textcolor{black}{LIGER overview.
 (a) Prefill uses low-bit scoring with query and head grouping to expand
 a shared candidate pool, followed by per-query refinement with native scores.
 (b) Decode retains native FP8 scoring and uses low-bit score bins
 for histogram-based token selection.}}
 \label{fig:liger-method}
 \vspace{-3mm}
\end{figure*}

\subsection{Overview}
\label{sec:design-overview}
{\color{black}\textsc{LIGER} optimizes prefill and decode according to their \textcolor{black}{distinct computational bottlenecks}.
\textcolor{black}{Figure~\ref{fig:liger-method} summarizes both paths.}
During prefill, it combines low-bit scoring with query
and head grouping to generate expanded, shared candidate pools.
Each query refines its candidates using the \textcolor{black}{native indexer scores}.
During decode, it retains native FP8 scoring and uses low-bit score bins
for histogram-based selection.\par}

{\color{black}
\subsection{Low-Bit Candidate Generation with Query Grouping}
\label{sec:query-grouping}
\paragraph{Extended RaBitQ quantization.}
The idea is to replace each \textcolor{black}{native key} with a compact direction
and a scalar correction, so queries can estimate inner products cheaply.
We describe Extended RaBitQ~\cite{gao2025multibitrabitq} using the DSA
key $\mathbf{k}_s$ and query head $\mathbf{q}_{t,h}$.
For a random orthogonal matrix $P$, let
$\mathbf{k}'_s=P^{\mathsf T}\mathbf{k}_s$ and
$\mathbf{q}'_{t,h}=P^{\mathsf T}\mathbf{q}_{t,h}$.
This shared rotation preserves inner products while randomizing the
vectors' orientation relative to the quantization grid.
With $b$ bits, each coordinate has only $2^b$ possible values:
\begin{equation}
 \mathcal{G}_b=\left\{j-\frac{2^b-1}{2}:
 j=0,\ldots,2^b-1\right\}^{d}.
 \label{eq:rabitq-grid}
\end{equation}
\par}

{\color{black}
Among these grid vectors, we select the direction closest to the key.
Since the key norm is fixed, maximizing cosine similarity gives
\begin{equation}
 \mathbf{c}_s=\underset{\mathbf{c}\in\mathcal{G}_b}{\arg\max}
 \frac{\langle\mathbf{c},\mathbf{k}'_s\rangle}{\|\mathbf{c}\|_2}.
 \label{eq:rabitq-quantization}
\end{equation}
{\color{black}
The quantized code preserves the key's direction approximately,
but its inner product with the query requires a scale correction.
We correct it as follows:}
\begin{equation}
 \widehat{\mathbf{q}_{t,h}^{\mathsf T}\mathbf{k}_s}
 =\|\mathbf{k}_s\|_2^2
 \frac{\langle\mathbf{c}_s,\mathbf{q}'_{t,h}\rangle}
 {\langle\mathbf{c}_s,\mathbf{k}'_s\rangle}.
 \label{eq:rabitq-estimator}
\end{equation}
Intuitively, the correction restores the code's component along the
original key.
It is stored once per key and reused across queries and heads.
Thus each estimate needs only a compact-code dot product and a scalar
rescaling, rather than reconstructing a \textcolor{black}{native key}.
\par}

\begingroup
\setlength{\intextsep}{4pt}
\setlength{\abovecaptionskip}{3pt}
\setlength{\belowcaptionskip}{0pt}
\begin{figure}[!ht]
 \centering
 \includegraphics[width=\linewidth]{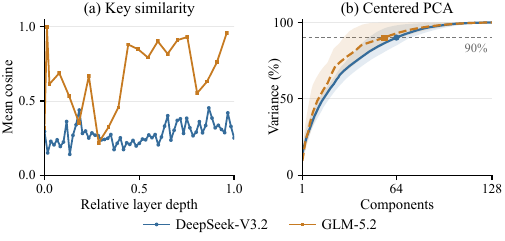}
 \caption{\textcolor{black}{(a) Mean cosine similarity between token keys.
 (b) Cumulative variance explained by PCA on centered keys
 from DeepSeek-V3.2 and GLM-5.2.}}
 \label{fig:key-distribution}
\end{figure}
\endgroup

{\color{black}
\paragraph{Adapting quantization to DSA.}
DSA ranks tokens by combining head scores after ReLU.
Figure~\ref{fig:key-distribution} shows that keys share a common
component and vary more in some directions than others.
\textcolor{black}{This can make token rankings sensitive to quantization.}
We now use the transformed coordinates
$\mathbf{k}'_s=A(\mathbf{k}_s-\boldsymbol{\mu})$ and
$\mathbf{q}'_{t,h}=A^{-\mathsf T}\mathbf{q}_{t,h}$,
\textcolor{black}{where $A$ is fitted offline and $\boldsymbol{\mu}$ is
estimated from the current prefix. These paired transforms preserve
centered inner products before quantization.}
The matrix $A$ makes the variation in centered keys more balanced
across directions.
We obtain the key code $\mathbf{c}_s$ using the same rule as in
Equation~\ref{eq:rabitq-quantization} and denote the \textcolor{black}{INT4-quantized query}
by $\widehat{\mathbf{q}}'_{t,h}$.
The corrected estimate becomes
\begin{equation}
 \widehat{\mathbf{q}_{t,h}^{\mathsf T}\mathbf{k}_s}
 =\|\mathbf{k}'_s\|_2^2
 \frac{\langle\mathbf{c}_s,\widehat{\mathbf{q}}'_{t,h}\rangle}
 {\langle\mathbf{c}_s,\mathbf{k}'_s\rangle}
 +\mathbf{q}_{t,h}^{\mathsf T}\boldsymbol{\mu}.
 \label{eq:liger-lowbit-dot}
\end{equation}
\textcolor{black}{The mean-offset term
$\mathbf{q}_{t,h}^{\mathsf T}\boldsymbol{\mu}$ restores the contribution
removed by centering and must be added before ReLU.} At a context length of 128K tokens, adaptation raises
GLM-5.2 recall from
$82.65\%$ to $95.05\%$ at the same candidate budget.
\par}

{\color{black}
\paragraph{Shared expansion and refinement.}
Nearby queries tend to have overlapping top-$k$ token sets,
motivating shared candidate generation across tiles of $B$ queries.
Each tile $T$ uses $r$ approximately uniformly spaced
representatives $\textcolor{black}{\mathcal{R}_{T}}$.
Each representative $a$ selects up to $C>k$ visible keys using low-bit
scores, forming $\textcolor{black}{\mathcal{C}_a}$.
Queries share their union and refine visible candidates with native scores:
{\color{black}
\begin{equation}
 \begin{aligned}
 \mathcal{C}_{T}&=\bigcup_{a\in\mathcal{R}_{T}}\mathcal{C}_a,\\
 \widehat{\mathcal{S}}_t&=\operatorname{TopK}_{k_t}
 \{I^{\mathrm{nat}}_{t,s}:s\in\mathcal{C}_{T}\cap\mathcal{V}_t\}.
 \end{aligned}
 \label{eq:liger-refinement}
\end{equation}
}
$\textcolor{black}{\mathcal{V}_t}$ contains the keys visible to query $t$, and
$k_t$ is its final selection budget.
\textcolor{black}{Here, $\operatorname{TopK}_{k_t}$ returns the $k_t$
token positions with the highest native scores.}
\par}
{\color{black}
Candidate expansion connects low-bit scoring with query grouping.
A larger budget can retain tokens whose ranks are perturbed by
quantization, while multiple representatives capture different queries'
relevance patterns. Low-bit scans and shared candidate construction
make this additional coverage affordable.
\textcolor{black}{Refining a union of $U\leq rC$ candidates costs
$O(BUHd)$ per tile, compared with $O(BLHd)$ for native scoring
over a prefix of length $L$.}
\par}

\subsection{Head Grouping}
\label{sec:head-grouping}
{\color{black}Heads with similar query directions tend to favor similar
keys, allowing their contributions to be approximated jointly with
fewer head-wise query--key inner products during coarse selection.
We reduce this work by partitioning heads into $G$ balanced groups
$\mathcal{H}_g$ and forming weighted query sums within each group.
\textcolor{black}{We merge positive and negative weights separately to
avoid cancellation between opposite-sign contributions before ReLU:}
\begin{equation}
 \begin{aligned}
 \mathbf{v}^{\pm}_{t,g}&=\sum_{h\in\mathcal{H}_g}
 \max(\pm w_{t,h},0)\mathbf{q}_{t,h},\\
 \textcolor{black}{\widetilde{I}}_{t,s}&=\sum_{g=1}^{G}\sum_{\sigma\in\{+1,-1\}}
\sigma\operatorname{ReLU}\!\left(\widehat{(\mathbf{v}^{\sigma}_{t,g})^{\mathsf T}\mathbf{k}_s}\right).
 \end{aligned}
 \label{eq:lowbit-grouped-score}
\end{equation}
}
{\color{black}
Here $\mathbf{v}^{\pm}_{t,g}$ are group $g$'s merged query vectors for
positive and negative head weights, with $\sigma$ selecting the sign branch.
The coarse score $\textcolor{black}{\widetilde{I}}_{t,s}$ estimates the relevance of key $s$
to query $t$. Each representative query uses at most $2G$ merged vectors,
scored with Equation~\ref{eq:liger-lowbit-dot}.
\par}

{\color{black}
We fit the groups offline to favor vectors in similar
directions. Starting from individual heads, we greedily pair equal-size
groups with a small average norm deficit,
$\sum_{\sigma}(\|\mathbf{v}^{\sigma}_a\|_2+
\|\mathbf{v}^{\sigma}_b\|_2-
\|\mathbf{v}^{\sigma}_a+\mathbf{v}^{\sigma}_b\|_2)$,
after per-query normalization.
Each round merges pairs in ascending deficit order, using
each group once, \textcolor{black}{halving the number of groups per round
until $G$ balanced groups remain.}
\par}

\color{black}
\subsection{Low-Bit Decode Selection}
\label{sec:decode-selection}
{\color{black}
Scoring dominates native prefill-selector
work, whereas top-$k$ selection and mapping dominate decode-selector work.
We therefore retain native FP8 scoring for decode and quantize its
output scores for histogram-based selection.

Scores are rounded to FP16 and mapped to $M$ ordered bins
\textcolor{black}{using the leading bits of their order-preserving
FP16 representation.} Higher bins correspond to larger scores.
Let $h_{t,j}$ count the visible tokens in bin $j$. For a query with
at least $k$ visible tokens, a suffix sum locates the boundary bin:
\begin{equation}
 N_t(j)=\sum_{b=j}^{M-1}h_{t,b},\qquad
 j_t^*=\max\{j:N_t(j)\geq k\}\textcolor{black}{.}
 \label{eq:decode-cutoff}
\end{equation}
Here $N_t(M)=0$. We first retain all $N_t(j_t^*+1)$ tokens in bins
with indices greater than $j_t^*$.
To reach $k$ tokens, we then collect $k-N_t(j_t^*+1)$ tokens from
the boundary bin $j_t^*$ in a fixed collection order, without
re-ranking by their original scores.
\textcolor{black}{Prefix sums of local token counts assign disjoint
output ranges for collection.} Approximation is confined
to token choices within the boundary bin.
\par}

\par\endgroup


\begingroup
\color{black}
\emergencystretch=1em
\setlength{\dbltextfloatsep}{7pt plus 1pt minus 1pt}
\setlength{\abovecaptionskip}{3pt}
\setlength{\belowcaptionskip}{0pt}
\Needspace{5\baselineskip}
\section{GPU Implementation}
\label{sec:implementation}

{\color{black}
The GPU implementation organizes computation around operand reuse,
contiguous candidate storage, and fused reduction and index mapping
(Figure~\ref{fig:gpu-execution}).
The main challenge is to preserve regular tiled computation even though
candidate membership varies across query tiles.
\par}

\begin{figure*}[t]
 \centering
 \includegraphics[width=\textwidth,trim=0bp 79bp 0bp 70bp,clip]{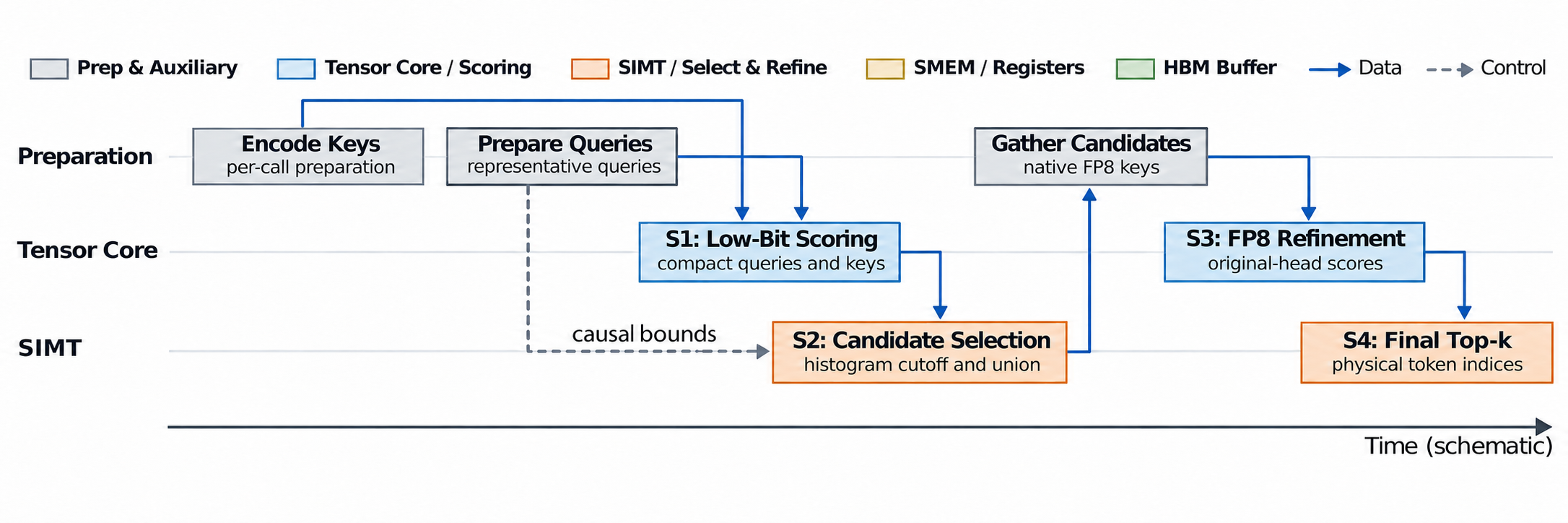}
 {\small (a) Logical execution dependencies\par}
 \vspace{2pt}
 \includegraphics[width=\textwidth,trim=5bp 22bp 5bp 60bp,clip]{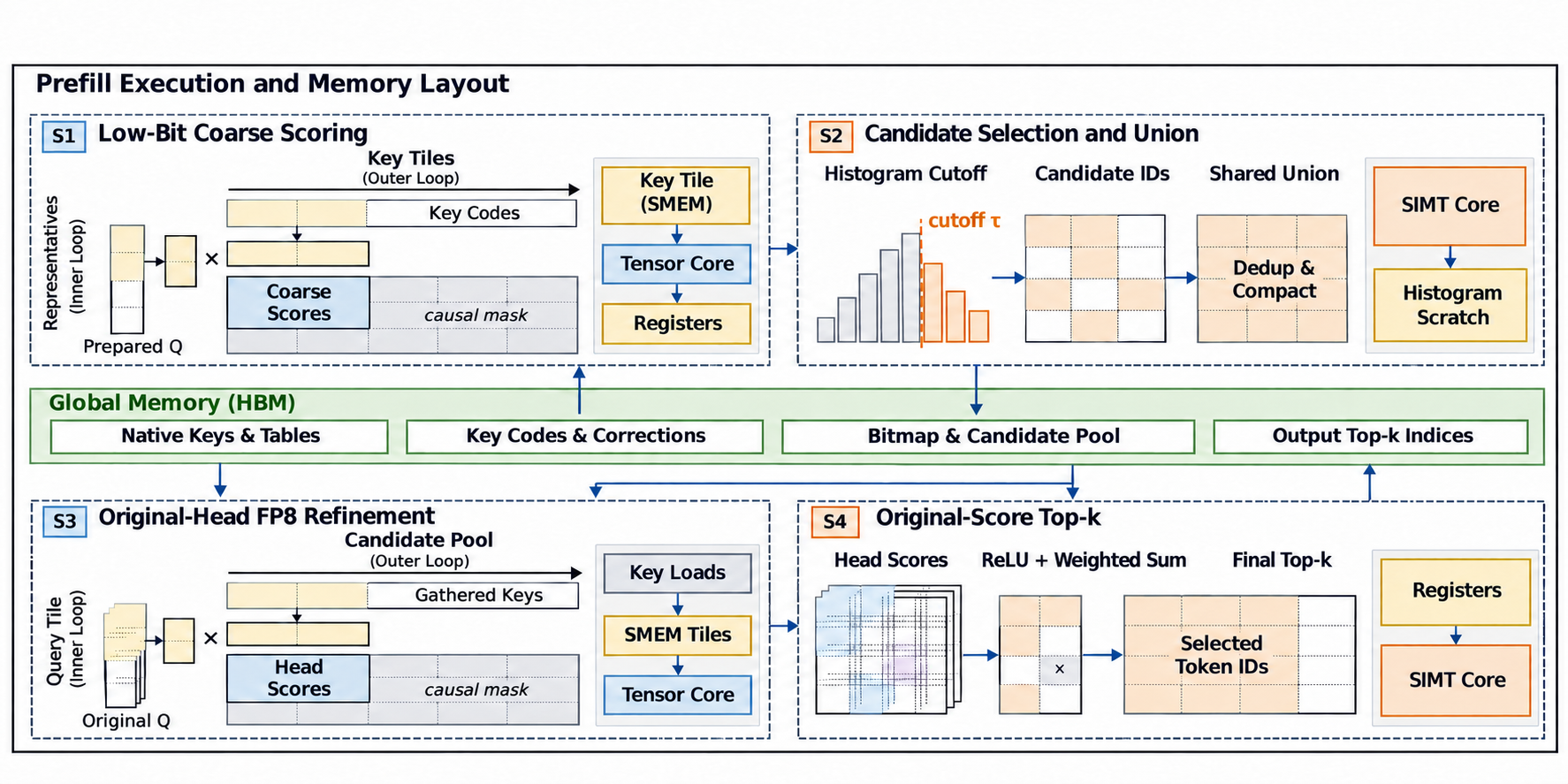}
 {\small (b) Data flow and memory organization\par}
 \caption{\textcolor{black}{Prefill kernel design in LIGER.
 (a) Execution dependencies. (b) Memory reuse across logical stages.
 }}
 \label{fig:gpu-execution}
\end{figure*}

{\color{black}
\paragraph{Tiled scoring and operand reuse \textcolor{black}{(S1)}.}
\textcolor{black}{The transform $A$ and head-group assignments are fitted
offline and kept in GPU memory. Prefix centering, encoding, and query
preparation run once per selector call.}
A thread block scores several representatives against the same key tile,
reusing shared-memory keys across queries and query operands across keys.
\textcolor{black}{Packed keys are unpacked into Tensor Core operands
as tiles are staged in shared memory}, while prepared query operands
remain in registers during the scan.
This organization amortizes key loading and unpacking across the
representatives without expanding the entire encoded prefix in HBM.
Integer Tensor Cores perform the dot products; the scoring epilogue
fuses score correction, ReLU, and head reduction with compact score
encoding and histogram construction.
\par}

{\color{black}
\paragraph{Shared candidate storage \textcolor{black}{(S2)}.}
Candidate selection consumes the coarse histograms and emits token IDs.
\textcolor{black}{An HBM bitmap deduplicates these IDs, and compaction
produces a unique candidate list. A gather kernel copies the corresponding
native FP8 keys and scales into a contiguous buffer shared by the query
tile. Gathering each unique candidate once avoids duplicating per-query
buffers.}
The buffer converts scattered accesses to the native key cache into a
regular sequence of key tiles for refinement.
The accompanying index map preserves the correspondence between pool
positions and original token IDs for final selection.
\par}

{\color{black}
\paragraph{Refinement and final selection \textcolor{black}{(S3--S4)}.}
The native FP8 scoring kernel combines dot products, ReLU, and weighted
head reduction, writing only aggregate candidate scores to HBM.
\textcolor{black}{Intermediate per-head scores stay on chip, avoiding
writeback and rereading of a separate per-head score tensor.}
Radix-based top-$k$ selection consumes these aggregate scores and maps
selected pool positions directly to token IDs during collection.
Using the pool's index map in the collection kernel avoids a separate
mapping pass over the selected positions.
\par}

{\color{black}
\paragraph{Decode.}
We implement the selection procedure in Section~\ref{sec:decode-selection}
as three GPU stages: fused scoring and histogram construction,
cutoff and offset computation, and token collection.
The scoring kernel writes \textcolor{black}{FP32 scores} for later collection while accumulating
the histogram, eliminating a separate histogram pass over those scores.
The cutoff kernel produces the boundary bin and output offsets, which
the collection kernel uses to write token IDs into disjoint output ranges.
\textcolor{black}{Figure~\ref{fig:eval-batch} evaluates a batched selector
against sequential per-request execution.}
\par}

\par\endgroup

\Needspace{10\baselineskip}
\begingroup
\color{black}
\raggedbottom
\emergencystretch=2em
\setlength{\textfloatsep}{6pt plus 1pt minus 1pt}
\setlength{\floatsep}{5pt plus 1pt minus 1pt}
\setlength{\intextsep}{5pt plus 1pt minus 1pt}
\setlength{\abovecaptionskip}{3pt}
\setlength{\belowcaptionskip}{0pt}
\section{Experimental Evaluation}
\label{sec:evaluation}

\paragraph{Setup}
{\color{black}
We evaluate DeepSeek-V3.2 and GLM-5.2 on NVIDIA H200 GPUs.
Software versions, model dimensions, and default selector settings
are listed in Appendix~\ref{app:experimental-setup}.
\par}



\subsection{Selector Performance \& Retrieval Quality}
\label{sec:eval-selector}

{\color{black}
Figures~\ref{fig:eval-selector} and~\ref{fig:eval-glm-selector}
show increasing selector speedup with context length in both execution
modes. Graph prefill reaches $10.46\times$ on DeepSeek-V3.2 at
extrapolated 256K and $8.28\times$ on GLM-5.2 at 256K.
The growing benefit is consistent with reducing the work of scanning
long prefixes. LIGER maintains high prefill recall across the
tested context lengths while keeping the candidate budget fixed.
In the measured DeepSeek configurations, LIGER provides both higher
prefill speedup and higher recall than HISA.
\textcolor{black}{At 256K, Graph decode reaches $5.90\times$ speedup
with $97.96\%$ recall on DeepSeek-V3.2 and $6.27\times$ with
$97.35\%$ recall on GLM-5.2.}
\par}

\par\smallskip\noindent\begin{minipage}{\linewidth}
\centering\includegraphics[width=\linewidth]{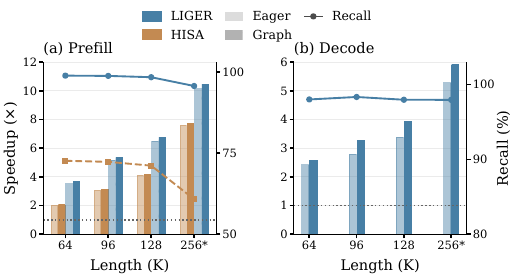}
\captionof{figure}{DeepSeek-V3.2 selector speedup and recall across lengths.}
\label{fig:eval-selector}
\end{minipage}\par\smallskip
\par\smallskip\noindent\begin{minipage}{\linewidth}
\centering\includegraphics[width=\linewidth]{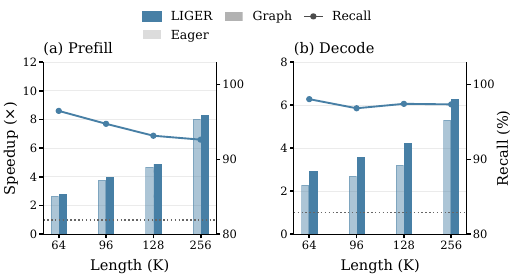}
\captionof{figure}{GLM-5.2 selector speedup and recall across lengths.}
\label{fig:eval-glm-selector}
\end{minipage}\par\smallskip

{\color{black}
Across the tested layers and six document domains, LIGER maintains
consistent acceleration and high domain-averaged recall;
Appendix~\ref{app:layers-domains} provides the detailed results.
\par}

\begin{figure*}[!t]
\centering\includegraphics[width=\textwidth]{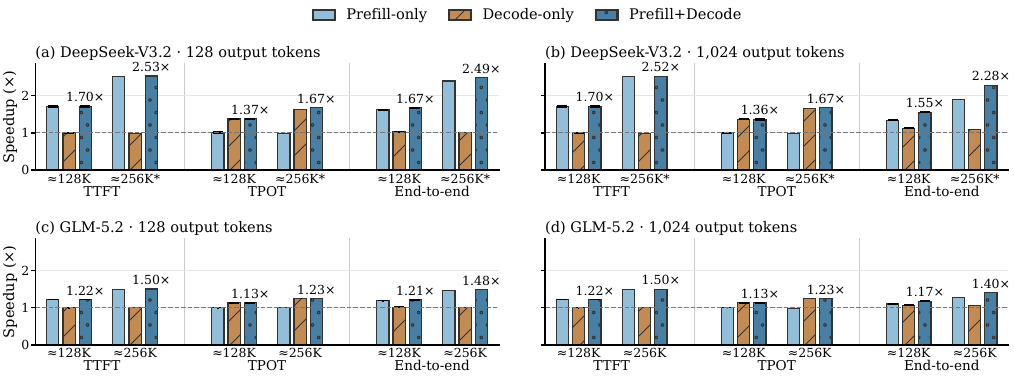}
\caption{End-to-end speedups by model, phase configuration, and output length.}
\label{fig:eval-e2e}
\end{figure*}

\begin{table*}[!t]
\caption{Downstream quality. Differences are in percentage points. $\uparrow$ indicates higher is better.}
\label{tab:eval-quality}\centering\scriptsize
\begin{tabular*}{\textwidth}{@{\extracolsep{\fill}}llrrlrrr@{}}
\toprule
Model & Evaluation & Questions & Mean input tokens & Metric & Native & Ours & $\Delta$ (pp) \\
\midrule
DeepSeek-V3.2 & RULER & 650 & 129,916 & Task macro $\uparrow$ & 90.82 & 89.45 & -1.37 \\
DeepSeek-V3.2 & LongBench v2 & 503 & 85,434 & Accuracy $\uparrow$ & 48.91 & 48.11 & -0.80 \\
DeepSeek-V3.2 & HELMET & 400 & 119,395 & EM $\uparrow$ & 57.00 & 56.50 & -0.50 \\
DeepSeek-V3.2 & HELMET & 400 & 119,395 & Substring EM $\uparrow$ & 70.75 & 70.25 & -0.50 \\
DeepSeek-V3.2 & HELMET & 400 & 119,395 & F1 $\uparrow$ & 69.07 & 68.71 & -0.36 \\
\midrule
GLM-5.2 & RULER & 1300 & 129,916 & Task macro $\uparrow$ & 95.48 & 94.85 & -0.63 \\
GLM-5.2 & LongBench v2 & 503 & 85,434 & Accuracy $\uparrow$ & 51.29 & 50.50 & -0.80 \\
GLM-5.2 & HELMET & 3103 & 121,717 & EM $\uparrow$ & 61.03 & 60.70 & -0.33 \\
GLM-5.2 & HELMET & 3103 & 121,717 & Substring EM $\uparrow$ & 73.55 & 73.20 & -0.36 \\
GLM-5.2 & HELMET & 3103 & 121,717 & F1 $\uparrow$ & 73.00 & 72.78 & -0.22 \\
\bottomrule
\end{tabular*}

\end{table*}

\subsection{End-to-End Performance \& Task Quality}
\label{sec:eval-e2e}

{\color{black}
Figure~\ref{fig:eval-e2e} compares prefill-only, decode-only, and
combined deployments with piecewise graph prefill and graph decode.
Combined deployment provides the largest end-to-end gains, reaching
$2.49\times$ on DeepSeek-V3.2 and $1.48\times$ on GLM-5.2 at
approximately 256K with 128 output tokens.
\textcolor{black}{With 1,024 output tokens at the same context length,
combined deployment retains $2.28\times$ and $1.40\times$ end-to-end
speedups on DeepSeek-V3.2 and GLM-5.2, respectively.}
\par}

{\color{black}
The single-output-token length sweep reaches $2.53\times$ TTFT speedup
on DeepSeek-V3.2 near 256K (Appendix~\ref{app:ttft}).
\par}

\paragraph{Downstream quality.}

{\color{black}
Table~\ref{tab:eval-quality} shows that most downstream metrics
decrease by less than one percentage point (1 pp) relative to Native.
DeepSeek-V3.2 shows a 1.37 pp decrease on RULER~\cite{hsieh2024ruler}.
Both models retain accuracy close to Native on
LongBench v2~\cite{bai2025longbenchv2}.
On HELMET~\cite{yen2025helmet}, EM, substring EM, and F1 all show
similarly small changes,
providing a consistent picture across the reported quality metrics.
Together with the retrieval measurements, these results show that the
observed acceleration is accompanied by broadly preserved task quality
on the evaluated \textcolor{black}{benchmarks}.
\par}

\subsection{Memory Costs}
\label{sec:eval-cost}

\par\smallskip\noindent\begin{minipage}{\linewidth}
\captionof{table}{Peak allocation and retained increase (LIGER minus Native). Ranges span 128 and 1,024 output tokens.}
\label{tab:eval-memory}\centering\scriptsize\setlength{\tabcolsep}{2pt}
\resizebox{\linewidth}{!}{\begin{tabular}{lrrrrr}
\toprule
Model & Input & Native & LIGER & Saved & Retained $\Delta$ \\
 & (tokens) & \multicolumn{4}{c}{GiB} \\
\midrule
\textcolor{black}{DeepSeek-V3.2} & 64,512 & 94.46 & $94.47\text{--}94.50$ & \textcolor{black}{$-0.04$ to $-0.01$} & +0.49 \\
\textcolor{black}{DeepSeek-V3.2} & 129,984 & 98.47 & $94.50\text{--}94.53$ & $3.94\text{--}3.97$ & \textcolor{black}{$+0.59$ to $+0.60$} \\
\textcolor{black}{DeepSeek-V3.2} & 261,056 & 108.96 & 104.21 & 4.75 & +0.66 \\
GLM-5.2 & 64,512 & 106.27 & $106.22\text{--}106.25$ & $0.02\text{--}0.05$ & +0.42 \\
GLM-5.2 & 129,984 & 110.28 & $106.25\text{--}106.28$ & $4.00\text{--}4.03$ & \textcolor{black}{$+0.54$ to $+0.55$} \\
GLM-5.2 & 261,056 & 123.11 & $118.55\text{--}118.56$ & 4.56 & +0.59 \\
\bottomrule
\end{tabular}
}
\end{minipage}\par\smallskip

{\color{black}
Table~\ref{tab:eval-memory} shows peak-memory savings of about 4 GiB
per GPU near 128K, with larger absolute savings near 256K.
Peak allocation stays close to Native at shorter inputs.
The lower peak is consistent with reduced temporary score storage:
LIGER stores compact coarse scores for representative queries and
restricts full-score refinement to the candidate pool, rather than
materializing full-prefix scores for every query.
Candidate keys are also gathered into one shared buffer per query tile,
avoiding duplicate per-query buffers.
These results show that long-context acceleration is accompanied by
lower execution peaks, with a modest increase in retained allocation.
\par}
{\color{black}
Cumulative prefix re-encoding contributes only a small fraction of
inference time, and complete-selector timing includes this online cost
(Appendix~\ref{app:encoding}).
\par}
\color{black}
\subsection{Ablation and Sensitivity Analysis}
\label{sec:eval-ablation}
\paragraph{Component contributions.}

{\color{black}
Table~\ref{tab:eval-components} shows that adding head grouping to
quantized query grouping raises mean document speedup from
$5.22\times$ to $6.49\times$ while maintaining recall above $98\%$.
This supports combining query reuse with reduced head-wise coarse
scoring to improve complete-selector efficiency.
Nominal candidate budgets match; the measured gains include both coarse
scoring and refinement over the resulting candidate unions.
\par}
\par\smallskip\noindent\begin{minipage}{\linewidth}
\captionof{table}{Component ablation at exact 128K.}
\label{tab:eval-components}\centering\scriptsize
\resizebox{\linewidth}{!}{\begin{tabular}{lrrr}
\toprule
Configuration & Time (ms) & Speedup & Recall (\%) \\
\midrule
Native & 25.33 & $1.00\times$ & 100.00 \\
Quantized query grouping & 4.86 & $5.22\times$ & 98.50 \\
+ Head grouping (LIGER) & 3.91 & $6.49\times$ & 98.26 \\
\bottomrule
\end{tabular}
}
\end{minipage}\par\smallskip

{\color{black}
Additional ablations of head grouping, distribution adaptation, and
key/query encoding precision appear in
Appendices~\ref{app:grouping-adaptation} and~\ref{app:encoding-precision}.
\par}

\paragraph{Tile size and candidate budget.}

{\color{black}
Figure~\ref{fig:eval-budget} demonstrates how tile size and candidate
budget control the speed--recall balance at 128K.
Larger tiles share candidate-generation work across more queries,
whereas smaller tiles favor query-specific candidate coverage.
Increasing the candidate budget improves recall through broader coverage,
with corresponding selection and refinement work.
The dashed line connects the Pareto-optimal measured configurations.
 The selected tile size of 512 and candidate budget
of 8192 lie on this frontier, achieving $98.26\%$ recall and
$6.60\times$ speedup. This illustrates how shared low-bit scoring
supports candidate expansion at an affordable cost.
\par}
\par\smallskip\noindent\begin{minipage}{\linewidth}
\centering\includegraphics[width=\linewidth]{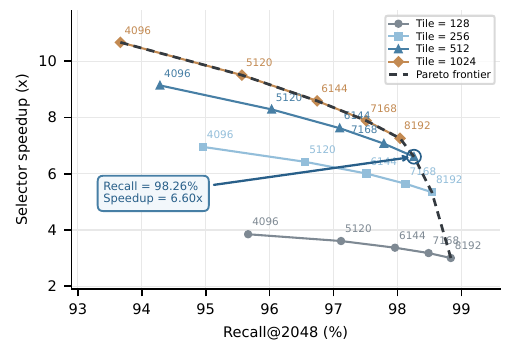}
\captionof{figure}{\textcolor{black}{DeepSeek-V3.2 sensitivity to query-tile size and candidate budget at 128K.} The dashed line connects measured Pareto-optimal points; connecting segments are visual guides.}
\label{fig:eval-budget}
\end{minipage}\par\smallskip

\color{black}
\subsection{Runtime Breakdown}
\label{sec:eval-runtime}

{\color{black}
Figure~\ref{fig:eval-runtime} shows that the two phases benefit from
different optimizations. Prefill reduces scoring work, leaving FP8
refinement as its largest remaining component. Decode replaces the
expensive native top-$k$ path with histogram cutoff and collection;
scoring and cutoff then account for most of its remaining work.
\par}

\par\smallskip\noindent\begin{minipage}{\linewidth}
\centering\includegraphics[width=\linewidth]{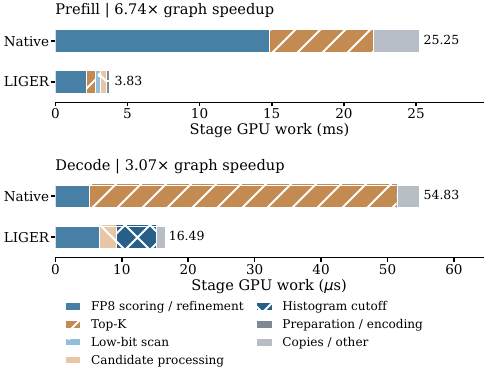}
\captionof{figure}{\textcolor{black}{Stage GPU work on DeepSeek-V3.2 at 128K.}}
\label{fig:eval-runtime}
\end{minipage}\par\smallskip

{\color{black}
Appendix~\ref{app:decode-batching} reports decode latency, speedup,
and retrieval recall across batch sizes.
\par}

\subsection{Cross-Hardware Evaluation}
\label{sec:eval-hardware}
{\color{black}
Figure~\ref{fig:eval-hardware} compares DeepSeek-V3.2 selector
speedups and retrieval recall on H200 and GB200 under Graph execution,
using the same budget and setting. Each speedup is
relative to Native on the corresponding GPU. On GB200, prefill and
decode speedups increase with context length, reaching $8.52\times$
and $4.56\times$ at extrapolated 256K, respectively. The corresponding
H200 speedups are $10.46\times$ and $5.90\times$.
Retrieval recall remains comparable across the two platforms.
Although Native runs approximately twice as fast on GB200 as on H200,
LIGER still provides consistent speedups in both prefill and decode.
\par}
\FloatBarrier
\begin{figure}[!htbp]
  \centering
  \includegraphics[width=\linewidth]{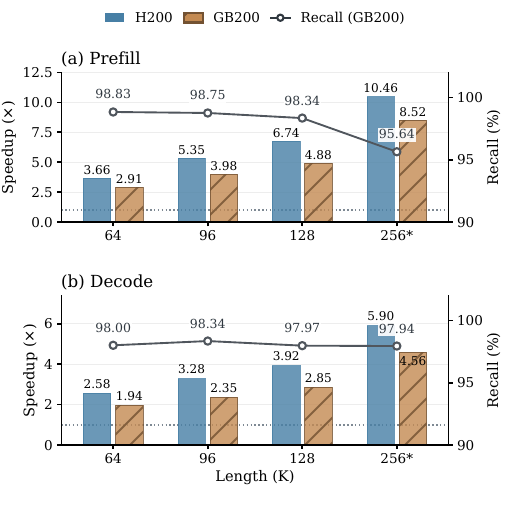}
  \caption{\textcolor{black}{DeepSeek-V3.2 selector performance under Graph execution:
  speedup over each GPU's Native baseline and GB200 recall.}}
  \label{fig:eval-hardware}
  \vspace{-6pt}
\end{figure}

\par\endgroup

\begingroup
\color{black}
\emergencystretch=1em
\Needspace{6\baselineskip}
\section{Related Work}
\label{sec:related-work}

\paragraph{Sparse-attention indexing.}
HISA~\citeyearpar{xu2026hisa} filters blocks before token-level scoring.
MISA~\citeyearpar{zhou2026misa} routes each query to selected indexer
heads. \textsc{LIGER} merges heads for coarse scoring.
PIVOT~\citeyearpar{liu2026pivot} shares candidates from one proxy query
per group. \textsc{LIGER} pools candidates from multiple low-bit
representative queries and refines them per query with native scores.
DoSA~\citeyearpar{meng2026dosa} uses certified pruning to preserve exact
top-$k$. \textsc{LIGER} uses approximate selection and measures recall
against the native top-$k$. Cross-layer reuse in
IndexCache~\citeyearpar{bai2026indexcache} and
IndexShare~\citeyearpar{zai2026glm52} can complement \textsc{LIGER} by
reducing how often the selector runs.

\paragraph{Retrieval-based attention.}
SparQ~\citeyearpar{ribar2024sparq} fetches KV entries using approximate
attention scores, and Quest~\citeyearpar{tang2024quest} selects KV pages
using query-dependent statistics.
PQCache~\citeyearpar{zhang2025pqcache} uses product-quantized keys, and
RetrievalAttention~\citeyearpar{liu2025retrievalattention} builds vector
indexes adapted to attention queries.
These methods retrieve KV entries for attention computation.

\paragraph{Low-bit representations.}
Compressed vector indexes balance search cost and retrieval
quality~\cite{aguerrebere2023lvq,johnson2021faiss}.
RaBitQ~\citeyearpar{gao2024rabitq} and Extended
RaBitQ~\citeyearpar{gao2025multibitrabitq} estimate inner products from
compact codes, motivating \textsc{LIGER}'s key encoding.
SageAttention2~\citeyearpar{zhang2025sageattention2} accelerates attention
with INT4 matrix products. 

\par\endgroup

\section{Conclusion}
\label{sec:conclusion}
\begingroup\color{black}
\textsc{LIGER} accelerates learned sparse attention in both prefill and
decoding. In prefill, low-bit scoring and grouping across queries and
heads reduce candidate-generation costs, enabling larger shared
candidate pools. Each query then reranks its candidates using native
indexer scores. In decoding, score binning accelerates top-$k$ selection
while retaining native FP8 scoring. Operand reuse, shared candidate
storage, and kernel fusion further reduce memory traffic. On both
evaluated models, \textsc{LIGER} speeds up the selector and end-to-end
inference while maintaining high retrieval recall and broadly preserving
downstream quality.
\par\endgroup

\Needspace{6\baselineskip}
\section*{Limitations}
\begingroup\color{black}
\paragraph{Serving settings.}
The benefits of decode acceleration depend on the serving workload,
with smaller relative gains at larger batch sizes in our evaluation.
Further optimization and evaluation under more diverse serving
conditions remain directions for future work.

\paragraph{Architecture coverage.}
This study focuses on two DSA-based models. Extending the approach
to other widely used attention architectures and model scales
requires further adaptation and evaluation, which we leave to
future work.
\par\endgroup


\FloatBarrier
\bibliography{references}

\clearpage
\appendix
\begingroup
\color{black}
\section{Experimental Setup Details}
\label{app:experimental-setup}

{\color{black}
We evaluate on NVIDIA H200 GPUs with SGLang 0.5.13.post1{\color{black}~\cite{zheng2024sglang}},
PyTorch 2.11.0, CUDA 13.0, Triton 3.6.0, FlashInfer 0.6.12{\color{black}~\cite{ye2025flashinfer}},
and Transformers 5.8.1. DeepSeek-V3.2 and GLM-5.2 use 64 and
32 indexer heads, respectively, with 128-dimensional indexing keys
and a final selection budget of 2,048 tokens.\par}
{\color{black}
Unless otherwise stated, the selector uses RB3 keys, INT4 queries,
$B=512$ query positions per tile, $r=8$ representatives,
$C=8192$ candidates per representative, and $G=8$ head groups.
Decode uses $M=2048$ score bins.
\par}
\par\endgroup

\begingroup
\color{black}
\raggedbottom
\setlength{\textfloatsep}{6pt plus 1pt minus 1pt}
\setlength{\floatsep}{5pt plus 1pt minus 1pt}
\setlength{\intextsep}{5pt plus 1pt minus 1pt}
\setlength{\abovecaptionskip}{3pt}
\setlength{\belowcaptionskip}{0pt}
\section{Supplementary Experiments}
\label{app:supplementary-experiments}

\subsection{Variation across Layers and Domains}
\label{app:layers-domains}

{\color{black}
Figure~\ref{fig:eval-layers} shows acceleration throughout the model,
with layer-wise mean speedups consistently above the native baseline.
The highest layer-wise mean speedup reaches $8.01\times$.
The document traces characterize how retrieval behavior varies across
layers. Layer 17 exhibits a pronounced recall drop across all tested
real-world documents, suggesting selective fallback to the native indexer
at such layers as a potential extension.

\par}

\par\smallskip\noindent\begin{minipage}{\linewidth}
\centering\includegraphics[width=.94\linewidth]{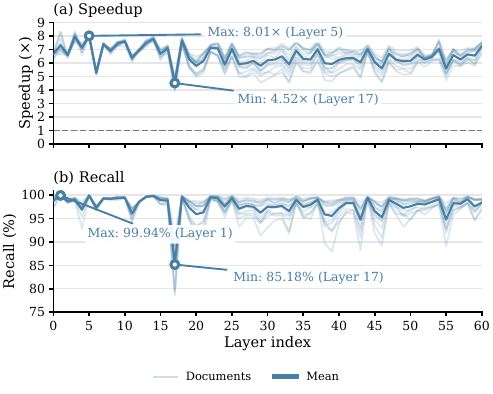}
\captionof{figure}{\textcolor{black}{Layer-wise selector performance on DeepSeek-V3.2 at 128K.}}
\label{fig:eval-layers}
\end{minipage}\par\smallskip

{\color{black}
In the cross-domain evaluation, LIGER maintains consistent acceleration
and high domain-averaged recall across all six domains
(Figure~\ref{fig:eval-domains}). Mean speedup reaches up to $6.76\times$ on
DeepSeek-V3.2 and $5.14\times$ on GLM-5.2. The highest
domain-averaged recall is $99.15\%$ and $96.78\%$, respectively.
Together, these evaluations demonstrate consistent benefits across
the tested layers and document domains.
\par}

\par\smallskip\noindent\begin{minipage}{\linewidth}
\centering\includegraphics[width=.94\linewidth]{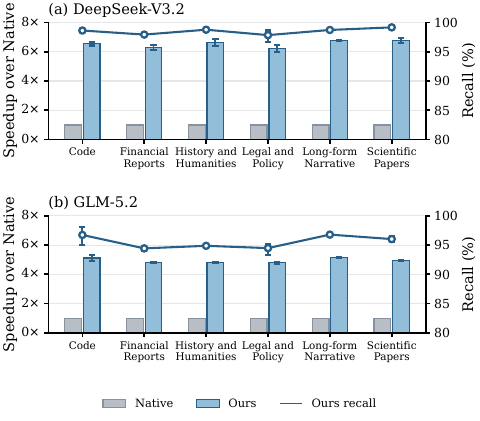}
\captionof{figure}{Selector performance across six domains at 128K.}
\label{fig:eval-domains}
\end{minipage}\par\smallskip

\subsection{Time to First Token across Input Lengths}
\label{app:ttft}

{\color{black}
The DeepSeek length sweep (Figure~\ref{fig:eval-ttft}) shows growing
TTFT benefits as prompts become longer, reaching $2.53\times$ near
256K. 
The increasing gains
at longer lengths demonstrate the method's effectiveness for
long-context inference.
\par\smallskip\noindent\begin{minipage}{\linewidth}
\centering\includegraphics[width=\linewidth]{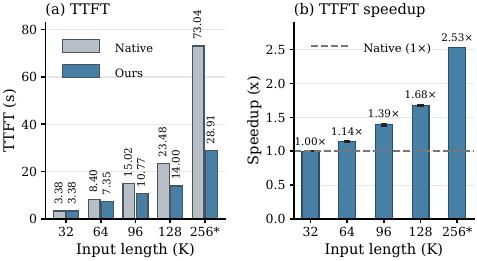}
\captionof{figure}{DeepSeek-V3.2 TTFT across input lengths with one output token.}
\label{fig:eval-ttft}
\end{minipage}\par\smallskip
\par}

\subsection{Prefix Encoding Costs}
\label{app:encoding}

{\color{black}
Figure~\ref{fig:eval-encoding}(a) shows the time to encode the visible
prefix once in a single layer. Because each new chunk re-encodes the
full visible prefix, cumulative encoding work grows as $O(L^2)$
with prompt length $L$ when chunk size is fixed.
We therefore sum encoding times across all layers and active chunks
in Figure~\ref{fig:eval-encoding}(b) to account for this repeated work.
Despite its quadratic growth, encoding remains a small fraction of
overall inference time in our measurements.
Given this small cost, we re-encode keys on demand rather than maintain
an additional persistent low-bit key cache, avoiding its memory and
maintenance overhead.
\par}
\par\smallskip\noindent\begin{minipage}{\linewidth}
\centering\includegraphics[width=\linewidth]{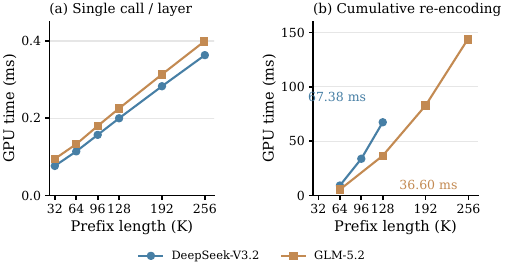}
\captionof{figure}{Single-call prefix encoding and cumulative re-encoding work.}
\label{fig:eval-encoding}
\end{minipage}\par\smallskip

\Needspace{8\baselineskip}
\subsection{Grouping and Distribution Adaptation}
\label{app:grouping-adaptation}
Table~\ref{tab:eval-adaptation} reports the full factorial comparison.
\par\smallskip\noindent\begin{minipage}{\linewidth}
\captionof{table}{Grouping and distribution adaptation. Bold rows denote the adopted configuration. Each cell reports recall (\%) / speedup ($\times$).}
\label{tab:eval-adaptation}\centering\scriptsize\setlength{\tabcolsep}{2pt}
\resizebox{\linewidth}{!}{\begin{tabular}{llrrrr}
\toprule
Grouping & Adaptation & 64K & 128K & 192K & 256K \\
\midrule
\multicolumn{6}{l}{\textit{DeepSeek-V3.2}} \\
\textbf{Learned} & \textbf{On} & \textbf{98.84 / 3.44} & \textbf{98.26 / 6.38} & \textbf{96.07 / 8.14} & \textbf{95.64 / 10.14} \\
Learned & Off & 98.79 / 3.49 & 98.31 / 6.48 & 95.76 / 8.29 & 95.59 / 10.30 \\
Contiguous & On & 98.54 / 3.30 & 97.72 / 6.27 & 95.23 / 7.81 & 94.92 / 9.77 \\
Contiguous & Off & 98.50 / 3.34 & 97.72 / 6.38 & 94.85 / 7.93 & 94.64 / 9.92 \\
\multicolumn{6}{l}{\textit{GLM-5.2}} \\
\textbf{Learned} & \textbf{On} & \textbf{97.44 / 2.72} & \textbf{95.05 / 4.89} & \textbf{93.53 / 6.53} & \textbf{91.98 / 7.86} \\
Learned & Off & 88.04 / 2.79 & 82.65 / 4.96 & 78.97 / 6.63 & 77.18 / 8.07 \\
Contiguous & On & 97.68 / 2.72 & 95.44 / 4.91 & 93.78 / 6.56 & 92.04 / 7.96 \\
Contiguous & Off & 88.78 / 2.80 & 83.20 / 4.97 & 79.79 / 6.65 & 77.72 / 8.13 \\
\bottomrule
\end{tabular}
}
\end{minipage}\par\smallskip

{\color{black}
Distribution adaptation provides a substantial recall improvement on
GLM-5.2: with learned grouping at 128K, the gain exceeds 12 percentage
points. DeepSeek-V3.2 already maintains high recall without adaptation,
and learned grouping improves recall over contiguous grouping across
the tested lengths. On \textcolor{black}{GLM-5.2}, both grouping choices achieve similar
recall after adaptation.
The comparison highlights the value of distribution adaptation for
\textcolor{black}{GLM-5.2} and learned grouping for \textcolor{black}{DeepSeek-V3.2}, supporting a design that addresses
differences in the models' indexer representations.
\par}
\subsection{Encoding Precision}
\label{app:encoding-precision}

{\color{black}
Figure~\ref{fig:eval-quantization} presents recall heatmaps for different
key and query quantization methods at 128K context.
The red boxes mark our RB3-key/INT4-query setting, which achieves
$98.26\%$ recall on DeepSeek-V3.2 and $95.42\%$ on GLM-5.2.
Although higher-precision alternatives can further improve recall,
we choose this setting to balance retrieval quality, representation
size, and GPU implementation cost.
RB key encoding also improves recall over uniform INT quantization
\textcolor{black}{at 2-bit precision (RB2 vs. INT2).}
\par}
\par\smallskip\noindent\begin{minipage}{\linewidth}
\centering\includegraphics[width=\linewidth]{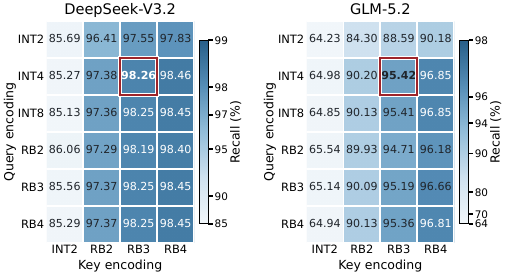}
\captionof{figure}{Key/query encoding recall at 128K.}
\label{fig:eval-quantization}
\end{minipage}\par

\Needspace{8\baselineskip}
\subsection{Decode Batching}
\label{app:decode-batching}

{\color{black}
Figure~\ref{fig:eval-batch} shows that the batched selector scales better
than sequential selector composition.
Its per-request latency decreases as batch size grows, showing improved
amortized processing efficiency.
However, relative speedup over Native decreases as batch size grows,
from $3.92\times$ at batch 1 to $1.72\times$ at batch 16.
Both implementations benefit from batching, but Native's per-request
latency falls more sharply.
Mean recall stays near $98.28\%$ across batch sizes, showing stable
retrieval quality alongside the batching gains.
\par}
\par\smallskip\noindent\begin{minipage}{\linewidth}
\centering\includegraphics[width=\linewidth]{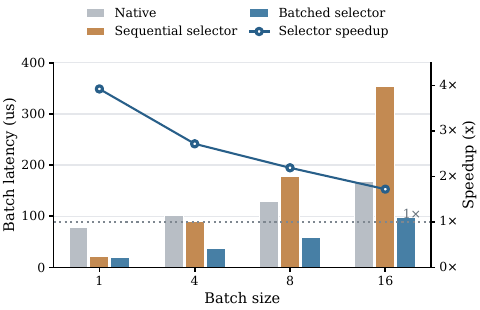}
\captionof{figure}{Decode batching: batch latency and paired geometric speedup.}
\label{fig:eval-batch}
\end{minipage}\par

\par\endgroup

\end{document}